\documentclass[12pt]{article}
\usepackage[a4paper,margin=2.6cm,top=2.6cm,bottom=3cm]{geometry}
\usepackage[T1]{fontenc}
\usepackage{mathpazo}
\usepackage[scaled=0.92]{helvet}
\usepackage{amsmath,amssymb,amsthm,graphicx,booktabs}
\usepackage[final]{microtype}
\usepackage{xcolor}
\definecolor{accent}{RGB}{24,40,72}% deep navy (text)
\definecolor{gold}{RGB}{242,183,5}% golden yellow (decoration)
\definecolor{cream}{RGB}{255,252,240}% box background
\definecolor{muted}{RGB}{100,100,96}
\usepackage{enumitem}
\setlist{nosep, leftmargin=14pt}
\usepackage[font=small,labelfont={sf,bf,color=accent},labelsep=period]{caption}
\usepackage{titlesec}
\titleformat{\section}{\normalfont\sffamily\large\bfseries\color{accent}}{\thesection}{0.8em}{}
\titleformat{\subsection}{\normalfont\sffamily\normalsize\bfseries\color{accent}}{\thesubsection}{0.8em}{}
\titlespacing*{\section}{0pt}{2.2ex plus .5ex minus .2ex}{1.0ex plus .2ex}
\titlespacing*{\subsection}{0pt}{1.8ex plus .4ex minus .2ex}{0.8ex plus .2ex}
\usepackage{fancyhdr}
\fancypagestyle{plain}{\fancyhf{}\fancyfoot[C]{\footnotesize\sffamily\color{muted}\thepage}}
\usepackage[colorlinks,linkcolor=accent,citecolor=accent,urlcolor=accent,
  pdftitle={Adversarial stability of null-space and residual networks},
  pdfauthor={Noah Keltsch, Johannes Schwab, Benjamin Walder, Simon Goeppel, Juergen Frikel, Markus Haltmeier}]{hyperref}

\newtheoremstyle{thm}{0pt}{0pt}{\itshape}{}{\sffamily\bfseries\color{accent}}{.}{0.5em}{}
\newtheoremstyle{rem}{0pt}{0pt}{\normalfont}{}{\sffamily\bfseries\color{accent}}{.}{0.5em}{}
\theoremstyle{thm}
\newtheorem{theorem}{Theorem}
\newtheorem{proposition}[theorem]{Proposition}

\theoremstyle{rem}
\newtheorem{remark}[theorem]{Remark}

\usepackage[most]{tcolorbox}
\tcbset{thmbox/.style={enhanced,breakable,sharp corners,boxrule=0pt,frame hidden,
  colback=cream,borderline west={2.5pt}{0pt}{gold},
  left=8pt,right=8pt,top=5pt,bottom=5pt,before skip=1.6ex,after skip=1.6ex}}
\tcolorboxenvironment{theorem}{thmbox}
\tcolorboxenvironment{proposition}{thmbox}
\tcolorboxenvironment{lemma}{thmbox}
\tcolorboxenvironment{corollary}{thmbox}
\tcolorboxenvironment{remark}{thmbox,colback=white,borderline west={1.2pt}{0pt}{gold}}

\newcommand{\R}{\mathbb{R}}
\newcommand{\Nt}{\mathcal{N}}
\newcommand{\PN}{P}
\newcommand{\PR}{P^{\perp}}
\newcommand{\Ap}{K^{+}}
\newcommand{\Lc}{L}
\newcommand{\ran}{\operatorname{ran}}

\renewenvironment{abstract}{\small\noindent\begin{minipage}{\linewidth}%
  {\sffamily\bfseries\color{accent}Abstract.}\ }{\end{minipage}}
\newenvironment{keywords}{\par\vspace{1.2ex}\small\noindent{\sffamily\bfseries\color{accent}Keywords.}\ }{\par}

\begin{document}
\thispagestyle{plain}
\begin{center}
{\sffamily\bfseries\LARGE\color{accent} Adversarial stability of null-space\\[0.3ex] and residual networks\par}
\vspace{2.2ex}
{\large Noah Keltsch$^{1}$, Johannes Schwab$^{2}$, Benjamin Walder$^{1}$,\\[0.3ex] Simon G\"oppel$^{1}$, J\"urgen Frikel$^{3}$, Markus Haltmeier$^{1}$\par}
\vspace{0.8ex}
{\small $^{1}$Department of Mathematics, University of Innsbruck, Austria\\
$^{2}$Data Science \& Intelligent Analytics, Hochschule Kufstein Tirol, Austria\\
$^{3}$Faculty of Computer Science and Mathematics, OTH Regensburg, Germany\\[0.4ex]
Corresponding author: \href{mailto:markus.haltmeier@uibk.ac.at}{\texttt{markus.haltmeier@uibk.ac.at}}\par}
\vspace{1.2ex}
{\small\sffamily\color{muted} Submitted conference paper (4-page proceedings version)\par}
\vspace{1ex}
{\color{gold}\rule{0.35\linewidth}{1.2pt}}
\end{center}
\vspace{1ex}

\begin{abstract}
Null-space networks add a learned correction to a regularized reconstruction
only in the null space of the forward operator, so their output is consistent
with the data. We show that, under adversarial perturbations, the
reconstruction error splits exactly into a range and a null-space component.
The range component equals that of the pseudoinverse, and its worst case is
computable for given noise; the null-space component is identical for a
null-space network and a residual network when their inner networks have the
same weights, and is bounded by a local cross-calmness constant of this
network. Accurate null-space completion forces this constant to be large for
images that differ mainly in the null space. Experiments in limited-angle CT illustrate these
results: data consistency controls the range but not the null space;
attacks on the total error mainly measure the pseudoinverse, and the network is
only tested by attacks on the null-space error.
\end{abstract}

\vspace{2ex}

\section{Introduction}\label{sec:intro}

Learned reconstructions can be unstable under small perturbations of the data
\cite{antun2020}, although carefully trained standard networks have also been
found about as robust to adversarial perturbations as total-variation
minimization \cite{genzel2023}. Gottschling et al.\ trace instabilities and hallucinations to
the kernel of the forward operator \cite{gottschling2025}. Null-space networks
(NSN) \cite{schwab2019,schwab2020} address this kernel explicitly: a learned
correction is added to a regularized reconstruction only in the null space, so
the output reproduces the measured data. Combined with a classical
regularization and a Lipschitz network, they form a convergent regularization
method \cite{schwab2019}; data-proximal variants relax the constraint
\cite{goeppel2023}. It is tempting to expect that data consistency also makes the
learned correction robust. We use adversarial attacks not as a model of an
attacker, but as a tool for worst-case analysis: they show how structured data
errors, such as model mismatch, can affect a reconstruction, which tests with
random noise do not reveal.

In this paper we show where the robustness of an NSN comes from and where it
does not. Its error splits exactly into a range component, which equals that
of the pseudoinverse and has a worst case computable for given noise, and a null-space
component, which coincides with that of a residual network with the same
weights (Prop.~\ref{prop:split}). Our main result, Thm.~\ref{thm:stab}, bounds
the worst-case error by these two parts, with the null-space part controlled by
a local cross-calmness constant; accurate null-space completion forces this
constant to be large whenever images with nearly equal data but different
null-space components exist (Thm.~\ref{thm:tradeoff}). Experiments in limited-angle CT
illustrate each statement.

\section{Null-space networks}\label{sec:setting}

Let $K\in\R^{m\times n}$ be the forward matrix with reduced singular value
decomposition $K=U\Sigma V^{\mathsf T}$, singular values
$\sigma_1\ge\dots\ge\sigma_{\min}>0$, pseudoinverse $\Ap=V\Sigma^{-1}U^{\mathsf T}$,
null space $\Nt=\ker K\subseteq\R^n$, and projectors $\PR=VV^{\mathsf T}$ and $\PN=I-\PR$ onto
$\Nt^\perp$ and $\Nt$. Then $\Ap K=\PR$ and $\|\Ap\|=1/\sigma_{\min}$. For any map
$\varphi\colon\R^n\to\R^n$ (a U-Net in our experiments), the residual network and the
NSN are
\begin{align}
\Phi_{I}(y)&=\Ap y+\varphi(\Ap y),\label{eq:res}\\
\Phi_{P}(y)&=\Ap y+\PN \varphi(\Ap y).\label{eq:nsn}
\end{align}
The NSN is data consistent, $K \Phi_{P}(y)=K\Ap y$, for every $\varphi$
\cite{schwab2019}. Note that the network input $\Ap y$ always lies in
$\Nt^\perp$, and the network term $\PN\varphi$ maps the measured component to the unmeasured one.

We consider data $y=Kx_0+e$ of an unknown $x_0\in\R^n$ with noise
$\|y-Kx_0\|=\|e\|\le\delta$, and adversarial perturbations $a\in\R^m$ added to
the data, with $\|a\|\le\epsilon$ (the attack budget). As usual for adversarial robustness \cite{antun2020,genzel2023}, we
perturb the measured data; for $e=0$ the analysis covers the classical worst
case over a noise ball around the exact data.

\section{Stability analysis}\label{sec:theory}

For a reconstruction $\Phi$, we call $\PN(\Phi(y+a)-x_0)$ and
$\PR(\Phi(y+a)-x_0)$ its null-space and range error. We split the error of an
NSN under a perturbation $a$ exactly and compare it
with a residual network (Prop.~\ref{prop:split}), bound its worst case
(Thm.~\ref{thm:stab}, our main result) and show that accuracy forces
sensitivity (Thm.~\ref{thm:tradeoff}).

\begin{proposition}[Exact split and architecture invariance]\label{prop:split}
Let $x_0\in\R^n$, $y=Kx_0+e$, and let $a\in\R^m$ be arbitrary. For a
map $\varphi\colon\R^n\to\R^n$, the range and
null-space errors of the two reconstructions satisfy
\begin{align*}
\PR(\Phi_{P}(y+a)-x_0)&=\Ap(e+a),\\
\PR(\Phi_{I}(y+a)-x_0)&=\Ap(e+a)+\PR\varphi(\Ap(y{+}a))\!,\\
\PN(\Phi(y+a)-x_0)&=\PN\varphi(\Ap(y+a))-\PN x_0,
\end{align*}
where the last identity holds for $\Phi\in\{\Phi_{I},\Phi_{P}\}$.
For $\epsilon>0$, the squared
worst range error is
\begin{equation}\label{eq:tr}
\max_{\|a\|\le\epsilon}\|\Ap(e+a)\|^2
=\max_{\|q\|\le\epsilon}(p+q)^{\mathsf T}\Sigma^{-2}(p+q)
\end{equation}
with the coefficients $p=U^{\mathsf T}e$ and $q=U^{\mathsf T}a$. This is a trust-region subproblem (maximizing a
quadratic function over a ball), whose global maximum can be computed exactly.
\end{proposition}
\begin{proof}
Since $\PR\Ap=\Ap$, $\PR\PN=0$ and $\Ap K=\PR$, we have
\begin{align*}
\PR\Phi_{P}(y+a)&=\PR\Ap(y+a)+\PR\PN\varphi(\cdot)\\
&=\PR x_0+\Ap(e+a),\\
\PR\Phi_{I}(y+a)&=\PR x_0+\Ap(e+a)+\PR\varphi(\Ap(y{+}a)).
\end{align*}
$\PN\Ap=0$ gives the null-space identity for both. In \eqref{eq:tr}, $q$ covers the ball $\|q\|\le\epsilon$
as $a$ covers $\|a\|\le\epsilon$, and $\|\Ap(e+a)\|^2=\|V\Sigma^{-1}(p+q)\|^2=(p+q)^{\mathsf T}\Sigma^{-2}(p+q)$.
\end{proof}

An attack on the total error of an NSN can thus spend its budget on the range
error, which grows by up to $\epsilon/\sigma_{\min}$ independently of the
network; the result then reflects the instability of $\Ap$, not the
robustness of the learned part. Only an attack on the
null-space error tests the network, and there NSN and residual network differ
only through the weights that training produces.

\begin{remark}[Training]\label{rem:train}
During training, the NSN minimizes $\sum_j\|\Phi_{P}(y_j)-x_j\|^2$ over the
weights of $\varphi$. The derivative with respect to the network output
$\varphi(\Ap y_j)$ is twice the null-space error $\PN(\Phi_{P}(y_j)-x_j)$, so by
the chain rule only this error drives training, whereas the residual network
is also trained on the range error.
\end{remark}

To bound the null-space error under attack, note that a perturbation $a$
with $\|a\|\le\epsilon$ changes the network input $\Ap y$ by $\Ap a$, which
ranges over
\[
E(\epsilon)=\{\Ap a:\|a\|\le\epsilon\}
=\{z\in\Nt^\perp:\|\Sigma V^{\mathsf T}z\|\le\epsilon\},
\]
an ellipsoid of semi-axes $\epsilon/\sigma_i\le\epsilon/\sigma_{\min}$. We
therefore measure the sensitivity of the network on this set: for
$x\in\Nt^\perp$, the \emph{local cross-calmness constant} is
\[
\Lc(x,\epsilon)=\sup_{z\in E(\epsilon)\setminus\{0\}}
\frac{\|\PN \varphi(x+z)-\PN \varphi(x)\|}{\|z\|}.
\]
It measures how strongly the network transfers changes of the measured
component into the unmeasured one; it is the calmness of $\PN\varphi$ at $x$
on $E(\epsilon)$. We also use the local modulus
$\omega(x,\epsilon)=\sup_{z\in E(\epsilon)}\|\PN\varphi(x+z)-\PN\varphi(x)\|
\le\Lc(x,\epsilon)\,\epsilon/\sigma_{\min}$.

\begin{theorem}[Adversarial stability]\label{thm:stab}
Fix $\epsilon>0$, let $\omega=\omega(\Ap y,\epsilon)$,
$\rho_0=\|\PN(\Phi_{P}(y)-x_0)\|$, and assume $\Lc=\Lc(\Ap y,\epsilon)<\infty$
(true if $\varphi$ is Lipschitz, e.g., a network with Lipschitz activations
such as ReLU). Consider the worst total, range and
null-space errors of the NSN,
\begin{align*}
\Delta&=\sup_{\|a\|\le\epsilon}\|\Phi_{P}(y+a)-x_0\|,\\
\Delta_{\PR}&=\sup_{\|a\|\le\epsilon}\|\PR(\Phi_{P}(y+a)-x_0)\|,\\
\Delta_{\PN}&=\sup_{\|a\|\le\epsilon}\|\PN(\Phi_{P}(y+a)-x_0)\|.
\end{align*}
Then
\begin{align}
&\max\{\Delta_{\PN},\Delta_{\PR}\}\le\Delta\le\sqrt{\Delta_{\PN}^2+\Delta_{\PR}^2},\label{eq:worst}\\
&\omega-\rho_0\le\Delta_{\PN}\le\omega+\rho_0\le\rho_0+\Lc\,\epsilon/\sigma_{\min} .\label{eq:stabN}
\end{align}
Moreover, the reconstruction is Lipschitz stable at $y$: for all $\|a\|\le\epsilon$,
\begin{equation}\label{eq:stab}
\|\Phi_{P}(y+a)-\Phi_{P}(y)\|\le\sqrt{1+\Lc^2}\,\|\Ap a\| .
\end{equation}
\end{theorem}
\begin{proof}
As $\PR$ and $\PN$ are orthogonal projectors, $\|\Phi_{P}(y+a)-x_0\|^2$ is the
sum of the squared range and null-space errors; the supremum of the sum lies
between the larger supremum and the sum of the suprema, which is
\eqref{eq:worst}. By \eqref{eq:nsn}, the difference
$\Phi_{P}(y+a)-\Phi_{P}(y)$ has the orthogonal components
$\Ap a\in\Nt^\perp$ and $\PN\varphi(\Ap y+\Ap a)-\PN\varphi(\Ap y)\in\Nt$, whose
norm is at most $\Lc\|\Ap a\|$ since $\Ap a\in E(\epsilon)$; this gives
\eqref{eq:stab}. Since $\PN\Phi_{P}(y)=\PN\varphi(\Ap y)$, the null-space
error under attack is $\PN\varphi(\Ap y+z)-\PN\varphi(\Ap y)$ plus the clean
null-space error, with $z=\Ap a$ ranging over $E(\epsilon)$; the triangle
inequality in both directions and $\|z\|\le\epsilon/\sigma_{\min}$ give
\eqref{eq:stabN}.
\end{proof}

By Prop.~\ref{prop:split}, $\Delta_{\PR}^2$ is the value of the trust-region
problem \eqref{eq:tr}. Thus the adversarial stability of an NSN is described by
two numbers: $\Delta_{\PR}$, determined by $K$ and computable for given noise, and
$\Delta_{\PN}$, governed by the network through $\Lc$, while \eqref{eq:stab} bounds
how far an attack can move the reconstruction itself. Up to the clean error
$\rho_0$, $\Delta_{\PN}$ is the local modulus $\omega$ of the network, which
every attack on the null-space error estimates from below; for a large network,
neither $\omega$ nor $\Lc$ can be computed exactly. Only this local cross part
near $\Ap y$ enters, whereas the convergence analysis of \cite{schwab2019}
assumes $\PN\varphi$ to be globally Lipschitz.

The next result shows that $\Lc$ cannot be small if the null-space completion
is accurate, in the spirit of the accuracy-stability trade-off of
\cite{gottschling2025}.

\begin{theorem}[Accuracy forces sensitivity]\label{thm:tradeoff}
Let $\thickmuskip=3mu \Phi\in\{\Phi_{I},\Phi_{P}\}$ and $x_1,x_2\in\R^n$ with $Kx_1\ne Kx_2$
and data $y_i=Kx_i+e$, and let $\rho_i=\|\PN(\Phi(y_i)-x_i)\|$ be the
null-space errors of their reconstructions. Then the perturbation
$a=K(x_2-x_1)$ satisfies $\Phi(y_1+a)=\Phi(y_2)$ and
\[
\|\PN(\Phi(y_1+a)-x_1)\|\ge\|\PN(x_1-x_2)\|-\rho_2 .
\]
If $\|a\|\le\epsilon$, then
\[
\Lc(\Ap y_1,\epsilon)\ge\frac{\|\PN(x_1-x_2)\|-\rho_1-\rho_2}{\|\PR(x_1-x_2)\|}.
\]
\end{theorem}
\begin{proof}
$y_1+a=Kx_2+e=y_2$, so $\Phi(y_1+a)=\Phi(y_2)$, as for any reconstruction
method \cite{gottschling2025}, and
$\|\PN(\Phi(y_2)-x_1)\|\ge\|\PN(x_2-x_1)\|-\rho_2$. For the second claim,
$\Ap y_1$ and $\Ap y_2$ differ by $z=\PR(x_2-x_1)\in E(\epsilon)\setminus\{0\}$. Since $\PN \Phi(y)=\PN\varphi(\Ap y)$
for both networks, their null-space outputs differ by at least
$\|\PN(x_1-x_2)\|-\rho_1-\rho_2$.
\end{proof}

If $x_1$ and $x_2$ differ substantially in the null space but only little in
$\Nt^\perp$, then $\|a\|$ is small and the lower bound on $\Lc$ is large: the
more accurately $\Phi$ completes $x_1$ and $x_2$, the larger the lower bound
on its worst null-space error, with or without data consistency.

\section{Numerical results}\label{sec:exp}

\subsection{Setup}
We simulate limited-angle parallel-beam CT with the ASTRA toolbox
\cite{vanaarle2016}: images of $128\times128$ pixels, 182 detector bins, and
120 of 180 equispaced angles, covering $[0^\circ,120^\circ)$. This gives the
system matrix $K_0\in\R^{21\,840\times16\,384}$. To remove its small, unstable
singular values, we use its truncated SVD $K_\tau$, which keeps all
$\sigma_i\ge\tau\sigma_1$ (on the choice of $\tau$ see \cite{schwab2020}), and set $K=K_\tau$ in Sections~\ref{sec:setting}
and~\ref{sec:theory}. Then $\Ap$ is stable, $\|\Ap\|\le1/(\tau\sigma_1)$, the
null space $\Nt$ consists of the directions of the discarded singular values,
and data $K_0x_0+e$ can be used directly, since $\Ap$ ignores the discarded
components; data consistency refers to $K_\tau$. Data are simulated with the
same discrete model on purpose, so that the theory can be checked exactly. We use the reference $\tau=4\cdot10^{-3}$, just below the smallest noise
level ($\dim\Nt=5\,234$; Table~\ref{tab:main}), further $4.4\cdot10^{-4}$ and
$6.2\cdot10^{-2}$, and, for each noise level, the $\tau$ that minimizes the
error of the truncated pseudoinverse. The noise has a uniformly
random direction and norm $\sigma_{\rm rel}\|K_0x_0\|$,
$\sigma_{\rm rel}\in\{0.5,1,2,5\}\%$. Each of these 16 runs uses 5\,000
single-ellipse phantoms; two runs with multi-ellipse phantoms at 1\% noise
give 18 runs. Both networks use the same U-Net with
17.3M parameters, trained with Adam for 50 epochs; at eight configurations,
each network is trained with three seeds.

Attacks are $\ell_2$ projected gradient ascent \cite{madry2018} on the total,
the null-space or the range error, with 50 steps of size $2.5\epsilon/50$ from
two random starts, restricted to $\ran K$, which loses nothing since $\Ap$
maps the remaining component of $a$ to zero. For each test sample, the budget $\epsilon=\|UU^{\mathsf T}e\|$ is the
norm of the noise that reaches the reconstruction. We report medians over 128
test samples; Fig.~\ref{fig:seeds} adds paired 95\% bootstrap intervals.

\begin{table}[t]
\centering
\caption{Median errors relative to $\|x_0\|$, total and split into range and
null-space component, single-ellipse phantoms, 1\% noise, $\tau=4\cdot10^{-3}$
(below the pseudoinverse-optimal $9.9\cdot10^{-3}$), 128 test
samples. Rows: no perturbation; a random one of norm $\epsilon$ in $\ran K$;
attacks with $\|a\|\le\epsilon$ on the total and on the null-space error.}\label{tab:main}
\setlength{\tabcolsep}{3.2pt}\footnotesize
\begin{tabular}{lcccccc}
\toprule
& \multicolumn{3}{c}{residual network} & \multicolumn{3}{c}{NSN}\\
\cmidrule(lr){2-4}\cmidrule(lr){5-7}
attack & total & range & null & total & range & null\\
\midrule
none         & 0.018 & 0.014 & 0.011 & 0.197 & 0.197 & 0.006\\
random       & 0.021 & 0.017 & 0.013 & 0.281 & 0.281 & 0.007\\
total error  & 0.396 & 0.182 & 0.332 & 0.880 & 0.877 & 0.028\\
null space   & 0.405 & 0.175 & 0.350 & 0.610 & 0.530 & 0.294\\
\bottomrule
\end{tabular}
\end{table}

\subsection{Range and null-space error}
Since $\epsilon$ is the norm of the noise already in the data, a random
perturbation of this size acts like a second noise realization (range
error of the NSN $\times\sqrt2$), whereas targeted attacks raise the total error of
the NSN 4.5-fold and that of the residual network 22-fold
(Table~\ref{tab:main}).

As Prop.~\ref{prop:split} states, the range error of the NSN equals that
of $\Ap$ in all runs and under all attacks (up to $10^{-6}$). The attack on its total error increases almost only this
component and, at the reference $\tau$, reaches about 97\% of the exact worst
case \eqref{eq:tr}
\cite{more1983}: it measures the truncation, not the network. The residual
network partly corrects the range component and damps the attack (range error
0.182 vs.\ 0.877). In total error, the NSN is therefore less robust at the
reference $\tau$ (attacked error 1.4--3 times that of the residual network),
close to it at the pseudoinverse-optimal $\tau$ (0.341 vs.\ 0.296 at 1\% noise, not shown),
and slightly more robust at $\tau=6.2\cdot10^{-2}$.

\begin{figure}[t]
\centering
\includegraphics[width=0.62\linewidth]{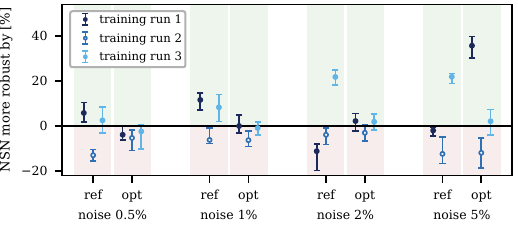}
\caption{Plotted is $\mathrm{med}(g_I-g_P)/\mathrm{med}(g_I)$, where $g_I$ and
$g_P$ are the increases of the relative null-space error of the residual
network and the NSN under the null-space attack, per test image (bars: 95\%
confidence intervals); above zero (green), the NSN is more robust.
ref, opt: reference and pseudoinverse-optimal $\tau$
(Sec.~\ref{sec:exp}). Both networks were trained three times with different
random initialization (training runs 1--3); single-ellipse phantoms.}\label{fig:seeds}
\end{figure}

On the null space, attacks raise the error of both networks to a similar
level (ratio 0.56--1.38 over all runs, including multi-ellipse phantoms). To reach the null space, the attack
must move the network input $\Ap y$, which is the range component itself;
hence the range error grows as well, for both networks (Table~\ref{tab:main}). Which
network is more robust here is decided by training, not by the architecture:
in five of eight configurations, two seeds give significant differences of
opposite sign (Fig.~\ref{fig:seeds}).

\subsection{Sensitivity and accuracy}
For budgets from 1/4 to 4 times the received noise (64 samples), the attacked null-space
error grows almost in proportion to $\epsilon$, consistent with
\eqref{eq:stabN}. The linearization of the network at $\Ap y$ does not predict
which network is more vulnerable (not shown): the attack moves the input far from $\Ap y$, so the relevant
quantity is $\Lc$ on $E(\epsilon)$ (Thm.~\ref{thm:stab}).

Without attack, the NSN completes the null space 1.6--2.1 times more
accurately than the residual network, but it is not more robust there. During
training, the ratio of attacked to clean null-space error grows for both
networks in all single-ellipse runs (not shown): accuracy is gained faster than
robustness, in line with Thm.~\ref{thm:tradeoff}.

\section{Conclusion}\label{sec:concl}

Data consistency fixes the range component of a null-space network to that of
the pseudoinverse. The null-space component is left to the network, governed
by a local cross-calmness constant that must grow with the accuracy of the
null-space completion for images that differ mainly in the null space.
Robustness should therefore be evaluated per component and by worst-case
analysis: random perturbations act like a second noise realization, targeted
ones are far stronger.

Null-space networks thus have clear strengths: their range behaviour is
exactly that of the pseudoinverse, so its worst case is known; training
concentrates on the null space, where they are more accurate; and their
robustness reduces to a single local quantity of the network. Their
limitations point to future work: the amplified noise in the measured
component, which data-proximal networks \cite{goeppel2023} address; the choice
of the truncation level; and the robustness in the null space, which requires
controlling $\Lc$ during training. The experiments use synthetic
phantoms and first-order attacks, which give lower bounds; the theory does not
depend on these choices.

\section{Compliance with ethical standards}\label{sec:ethics}
This is a simulation study with synthetic phantoms; no ethical approval was
required.

\section{Acknowledgments}\label{sec:ack}
Funded by the Land Tirol (Tiroler Nachwuchs\-forscher*innen\-f\"or\-de\-rung, project
``Nullspace Learning f\"ur KI-Sicherheit'', F.52820/5-2025). The authors
have no competing interests.
The authors used Claude (Anthropic) as an assistant for code and evaluation
(Sec.~\ref{sec:exp}), proofs (Sec.~\ref{sec:theory}), and text (all sections);
they checked all results and proofs and take full
responsibility for the content.

\bibliographystyle{IEEEbib}
\bibliography{refs}

\begin{thebibliography}{1}

\bibitem{antun2020}
V.~Antun, F.~Renna, C.~Poon, B.~Adcock, and A.~C. Hansen,
\newblock ``On instabilities of deep learning in image reconstruction and the
  potential costs of {AI},''
\newblock {\em Proc. Natl. Acad. Sci. USA}, vol. 117, no. 48, pp. 30088--30095,
  2020.

\bibitem{genzel2023}
M.~Genzel, J.~Macdonald, and M.~M{\"a}rz,
\newblock ``Solving inverse problems with deep neural networks -- robustness
  included?,''
\newblock {\em IEEE Trans. Pattern Anal. Mach. Intell.}, vol. 45, no. 1, pp.
  1119--1134, 2023.

\bibitem{gottschling2025}
N.~M. Gottschling, V.~Antun, A.~C. Hansen, and B.~Adcock,
\newblock ``The troublesome kernel: On hallucinations, no free lunches, and the
  accuracy-stability tradeoff in inverse problems,''
\newblock {\em SIAM Rev.}, vol. 67, no. 1, pp. 73--104, 2025.

\bibitem{schwab2019}
J.~Schwab, S.~Antholzer, and M.~Haltmeier,
\newblock ``Deep null space learning for inverse problems: convergence analysis
  and rates,''
\newblock {\em Inverse Problems}, vol. 35, no. 2, pp. 025008, 2019.

\bibitem{schwab2020}
J.~Schwab, S.~Antholzer, and M.~Haltmeier,
\newblock ``Big in {J}apan: Regularizing networks for solving inverse
  problems,''
\newblock {\em J. Math. Imaging Vision}, vol. 62, no. 3, pp. 445--455, 2020.

\bibitem{goeppel2023}
S.~G{\"o}ppel, J.~Frikel, and M.~Haltmeier,
\newblock ``Data-proximal null-space networks for inverse problems,''
  arXiv:2309.06573, 2023.

\bibitem{vanaarle2016}
W.~van Aarle et~al.,
\newblock ``Fast and flexible {X}-ray tomography using the {ASTRA} toolbox,''
\newblock {\em Opt. Express}, vol. 24, no. 22, pp. 25129--25147, 2016.

\bibitem{madry2018}
A.~Madry, A.~Makelov, L.~Schmidt, D.~Tsipras, and A.~Vladu,
\newblock ``Towards deep learning models resistant to adversarial attacks,''
\newblock in {\em Proc. ICLR}, 2018.

\bibitem{more1983}
J.~J. Mor{\'e} and D.~C. Sorensen,
\newblock ``Computing a trust region step,''
\newblock {\em SIAM J. Sci. Stat. Comput.}, vol. 4, no. 3, pp. 553--572, 1983.

\end{thebibliography}

\end{document}